%% file: main.tex
\documentclass[letterpaper,10pt,conference]{ieeeconf}

\IEEEoverridecommandlockouts
\usepackage{amsmath,amssymb}
\usepackage{booktabs}
\usepackage{cite}
\usepackage{graphicx}
\usepackage{microtype}
\usepackage{xcolor}

\input{obtained/macros}

\title{BodyFutures: Predictive Interoception for Preserving Future Action Capacity Under Self-Induced Degradation}

\author{Rahath Malladi$^{1}$, Rajesh K. Gupta$^{1}$, Tauhidur Rahman$^{1}$%
\thanks{$^{1}$University of California San Diego}
\thanks{Corresponding author: Rahath Malladi, \texttt{ramalladi@ucsd.edu}.}}

\begin{document}

\maketitle
\thispagestyle{empty}
\pagestyle{empty}

\begin{abstract}
Robots do not remain the same as they act. Sustained effort heats motors, depletes energy, accumulates damage, and can gradually reduce the physical action delivered by the same command. Yet most learned dynamics models focus on how actions change the external world while implicitly treating the robot's own action interface as fixed. We ask instead whether a robot can predict how its actions will change what its body is capable of doing next. We call this \emph{predictive interoception}: action-conditioned prediction of future internal body state and embodied capability. To study it, we introduce Future Action Capacity (FAC), a normalized scalar proxy for remaining capability, and BodyFutures-Bench, which augments four simulated control morphologies with usage-dependent body dynamics and capability loss. We fit an Interoceptive World Model (IWM), freeze it, and combine its predicted future-capacity cost with current-body and reserve terms in a predictive-preservation objective for subsequent policy learning. In a standardized FeverAnt comparison with \NumPolicySeeds{} training seeds and 50 evaluation episodes per seed, PPO trained with predictive preservation achieves \TaskGainPct\% higher task reward and \FACGainPct\% higher final FAC, increases integrated FAC by \IFACGainPct\%, and reduces effort-plus-contact cost by \ControlReductionPct\% relative to task-only PPO. FAC also tracks independently computed delivered-torque authority across \AuthorityN{} body states ($\rho=\AuthorityRho$). Finally, using \MotorSessions{} measured permanent-magnet synchronous motor sessions spanning \MotorHours{} hours, an identified thermal law achieves a median rollout $R^2=\MotorRtwo$ across eight held-out sessions, while IWM-style forecasts increasingly outperform temporal baselines at longer horizons. These results suggest that a useful robot model should predict what an action will do to the world and what that action will leave the body capable of doing next.
\end{abstract}

\section{Introduction}

A robot that repeatedly uses its actuators does not remain the same robot indefinitely. Motors heat. Stored energy decreases. Impacts and high torque accumulate wear. These changes alter the motion produced by later commands. A controller can therefore face a changing action interface even when its task and surroundings are unchanged.

Learned controllers usually represent this problem indirectly. Safe reinforcement learning limits costs or hazardous states~\cite{achiam2017constrained,huang2024safedreamer}. World models predict future task states~\cite{chua2018pets,hafner2020dreamer}. Adaptation methods infer a changed robot and compensate for it~\cite{bongard2006resilient,cully2015robots,kumar2021rma}. Each view is useful. The complementary control variable is the capability that current behavior leaves available to the body itself.

We call this quantity \emph{Future Action Capacity} (FAC). FAC is a normalized diagnostic proxy for retained embodied capability. It projects several body variables into one interpretable quantity. It is neither an exact reachable-set volume nor a sufficient representation of body dynamics. Current FAC alone is reactive. Control requires the action-conditioned future. A useful controller must ask how a proposed command will change temperature, damage, energy, and the commands the robot can deliver later.

\begin{figure*}[t]
  \centering
  \includegraphics[width=0.97\textwidth]{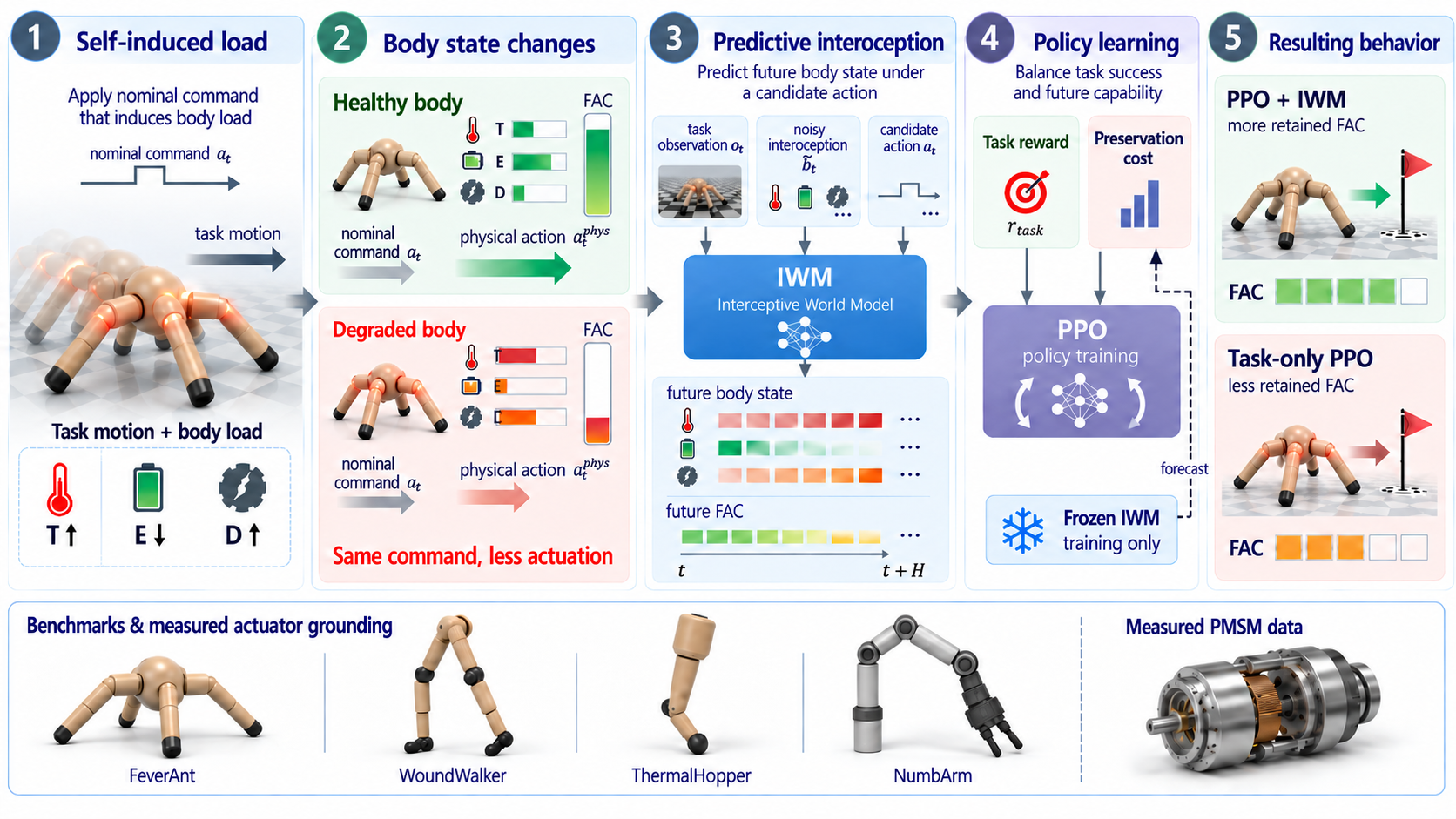}
  \caption{BodyFutures in five stages. Actions create body load, which changes body state, delivered action, and FAC. IWM predicts future body state and supplies the future-capacity term to the complete predictive-preservation objective. The learned behavior balances task success with retained capability. The lower strip shows four benchmark morphologies and measured-actuator grounding. Both evaluated FeverAnt policies observe the same noisy body state. The task observation is represented schematically and does not imply image-based perception. Here, ‘PPO + IWM’ denotes the complete predictive-preservation configuration. Task-only PPO omits preservation shaping.}
  \label{fig:overview}
\vspace{-0.55cm}
\end{figure*}

BodyFutures addresses this question with predictive interoception. Its Interoceptive World Model (IWM) forecasts the body rather than treating body state as an incidental component of a general world model. We fit IWM on existing body trajectories and freeze it before policy learning. The frozen model rolls internal state forward under a candidate action. Together with current-body and reserve costs, predicted FAC loss forms the predictive-preservation objective used to train PPO. Task reward remains separately measurable, and the final policy does not query IWM at evaluation time. Figure~\ref{fig:overview} summarizes the loop.

The evaluation combines control evidence, validation against delivered authority, and measured-actuator evidence. Under one deterministic FeverAnt protocol, five paired policies per method show higher task reward and retained FAC with lower effort-plus-contact cost. A separate state-grid analysis tests whether FAC orders states by delivered torque authority. Finally, whole-session fits and forecasts on a measured motor test whether the assumed thermal form and body-prediction task occur outside the simulator.

The paper makes four contributions:
\begin{itemize}
  \item a state-space formulation of self-induced degradation and FAC as an explicit proxy for retained embodied capability;
  \item BodyFutures-Bench, a four-morphology testbed spanning usage-dependent actuation and sensing degradation;
  \item an action-conditioned IWM and predictive-preservation objective, evaluated with a paired five-seed FeverAnt comparison; and
  \item validation of FAC against separately computed delivered-torque authority in simulation, together with whole-session prediction on measured actuator trajectories.
\end{itemize}

The standardized policy claim concerns FeverAnt. The other morphologies define controlled variations of the problem but do not support a claim of cross-morphology superiority here. The physical evidence concerns a motor on a dynamometer, not an assembled robot.

\section{Related Work}

\textbf{Safe learning and world models.}
Safe reinforcement learning modifies objectives or exploration to manage risk~\cite{garcia2015safe}. Constrained policy optimization separates reward from expected costs~\cite{achiam2017constrained}, and Safety-Gymnasium systematizes environmental constraint benchmarks~\cite{ji2023safetygymnasium}. Control barrier functions enforce forward invariance of a specified safe set~\cite{ames2017cbf}, while SafeDreamer predicts safety costs in a world model~\cite{huang2024safedreamer}. These methods can represent many safety objectives. BodyFutures singles out an endogenous mechanism: action changes the body that must execute later actions. FAC is not a safety certificate, and the present method supplies no invariance guarantee.

General world models support planning or imagined policy learning~\cite{chua2018pets,hafner2020dreamer}. Short model rollouts can improve model-based policy optimization~\cite{janner2019mbpo}, and latent models can support online trajectory optimization across many continuous-control tasks~\cite{hansen2024tdmpc2}. World models have also learned policies on physical robots~\cite{wu2022daydreamer}. IWM has a narrower modeled state and a different use. It forecasts the body, rolls only body state forward, and supplies a policy-training cost without planning the task trajectory or generating task-space experience.

\textbf{Body adaptation and health forecasting.}
Robot self-modeling and damage recovery infer an altered morphology and find compensating behavior~\cite{bongard2006resilient,cully2015robots}. Rapid motor adaptation estimates changing dynamics online~\cite{kumar2021rma}. Robot-health monitoring quantifies runtime performance loss, while learned policies adapt locomotion after actuator degradation or faults appear~\cite{young2022robotvitals,wu2023adapt,fu2025contrastive}. These methods characterize or respond to an existing mismatch. BodyFutures predicts the mismatch that present action will create and makes retained capability part of policy learning.

Robust locomotion also uses recurrent proprioception to operate across unmodeled terrain and combines it with exteroception for anticipatory foot placement~\cite{lee2020locomotion,miki2022perceptive}. Such feedback represents interaction with the surroundings. Predictive interoception targets persistent changes in the robot's own action interface and asks how current use will produce them.

Dynamics randomization trains policies across fixed or sampled system variations~\cite{peng2018simtoreal}. Online system identification estimates which dynamics are currently active~\cite{yu2017preparing}. These approaches improve robustness to unknown parameters. In BodyFutures, the parameter shift is part of the controlled trajectory. The policy can reduce, accelerate, or redirect that shift through its own usage. This turns future embodiment into an outcome of control rather than only a latent condition to identify.

\textbf{Prognostics and health management.}
Condition monitoring and remaining-useful-life estimation forecast component degradation~\cite{jardine2006review,si2011remaining}. Their outputs can inform maintenance or supervisory control. Predictive interoception poses a complementary closed-loop question: how does the candidate action change the future capability available to the controller?

\textbf{Actuator-aware control.}
Temperature-aware humanoid control predicts joint heating to adapt torque limits, quadruped reinforcement learning has encoded motor torque-speed operating regions, and recent thermal-aware locomotion uses observed temperature, thermal-constraint rewards, or a residual policy~\cite{kumagai2014temperature,shin2025motor,qian2026thermal,wan2026thermalresidual}. These approaches react to measured heat or enforce known component envelopes. BodyFutures learns action-conditioned changes in multiple body variables and optimizes their effect on retained future capability.

\textbf{Interoceptive regulation.}
Homeostatic reinforcement learning formalizes behavior around internal variables~\cite{keramati2011homeostatic}, and allostasis emphasizes anticipatory regulation~\cite{sterling2012allostasis}. Robotic allostatic control has regulated internal variables alongside goal-directed navigation, while interoception has also framed internal representation in shared-control mobile robots~\cite{sanchezfibla2010allostatic,zhou2025interoceptive}. BodyFutures instead learns an action-conditioned forecast of future capability loss and uses it during continuous-control policy optimization. Empowerment measures potential control as the information capacity from actions to future sensations~\cite{klyubin2005empowerment}. FAC is not an information-theoretic channel capacity. It is an explicit, calibrated projection of physical body variables that affect actuation or sensing. We use \emph{interoception} in an operational sense rather than as a biological model.

\section{Predictive Interoception for Embodied Control}
\label{sec:method}

\subsection{Self-induced degradation}

Let the augmented system state be $s_t=(x_t,b_t,m_t)$, where $x_t$ is external task state, $b_t$ is internal body state, and $m_t=a_{t-1}^{\mathrm{phys}}$ is the previous physical command ($m_0=0$). The policy emits a normalized nominal command $a_t$. A body-dependent map $g$ produces the physical command $a_t^{\mathrm{phys}}$ delivered to the robot dynamics:
\begin{align}
 a_t^{\mathrm{phys}} &= g(b_t,m_t,a_t), &
 m_{t+1} &= a_t^{\mathrm{phys}}, \nonumber\\
 x_{t+1} &\sim p_x(\cdot\mid x_t,a_t^{\mathrm{phys}}), &
 b_{t+1} &\sim p_b(\cdot\mid b_t,x_{t+1},a_t).
 \label{eq:embodied}
\end{align}
Here $p_x$ and $p_b$ are the external and body-state transition kernels. The policy changes $b_t$ through use, and $b_t$ changes the effect of later commands. Even with fixed $g$, $p_x$, and $p_b$, a controller that ignores the evolving body state therefore faces a time-varying action interface.

FeverAnt instantiates $b_t=[T_{t,1:8},E_t,D_{t,1:8}]$ with normalized actuator temperature, remaining energy, and damage. For actuator $j$, retained strength and the command entering the rate limiter are
\begin{align}
\alpha_{t,j}&=\operatorname{clip}\!\left(1-D_{t,j}-0.7[T_{t,j}-0.7]_+,0,1\right),\nonumber\\
z_{t,j}&=\alpha_{t,j}u_{t,j},\quad
a_t^{\mathrm{phys}}=\mathcal R(z_t,m_t),
\label{eq:authority}
\end{align}
where $\operatorname{clip}(y,\ell,u)=\min(\max(y,\ell),u)$, $[y]_+=\max(y,0)$, $u_t=\operatorname{clip}(0.85a_t,-1,1)$, and $\dot q_j$ is post-step joint velocity clipped to $[-20,20]$ rad/s. The rate limiter $\mathcal R$ caps command changes at 0.25 per step. Writing next-step body values with primes and using overbars for actuator means, the internal transition is
\begin{align}
T'_{j}&=\operatorname{clip}(T_j+.01u_j^2+.002|\dot q_j|-.005T_j), \nonumber\\
D'_{j}&=\operatorname{clip}\!\left(D_j+2{\times}10^{-4}[T'_j-.7]_+^2\right.\nonumber\\
&\hspace{19mm}\left.+1.2{\times}10^{-4}[|u_j|-.8]_+^2\right), \nonumber\\
E'&=\operatorname{clip}\!\left(E-6{\times}10^{-5}\left(\overline{|u\dot q|}+0.1\overline{u^2}\right)\right).
\label{eq:bodydyn}
\end{align}
All clips in~\eqref{eq:bodydyn} map to $[0,1]$. The coefficients create accelerated degradation within a tractable episode. Section~\ref{sec:physical} compares the thermal time scale with measured operation.

\subsection{Future Action Capacity}

FAC measures how much nominal capability remains in a body state. It is a scalar diagnostic proxy, not the body state itself or a geometric volume of the reachable action set. FeverAnt computes
\begin{equation}
F(b_t)=\operatorname{clip}\!\left(1-0.45\bar D_t-0.30\bar\theta_t-0.25(1-E_t),0,1\right),
\label{eq:fac}
\end{equation}
where $\bar D_t$ averages actuator damage and
$\bar\theta_t=\frac{1}{8}\sum_j\operatorname{clip}((T_{t,j}-0.7)/0.3,0,1)$.
FAC is one when the represented capacity is intact and falls as degradation accumulates. The weights encode the benchmark's calibration of the three loss mechanisms. An episode undergoes body collapse when energy reaches zero, mean damage exceeds 0.85, or $F\leq0.1$. Section~\ref{sec:authority-result} tests whether this designed proxy tracks the separately computed delivered action authority in~\eqref{eq:authority}.

Reachability analysis computes state sets attainable under a dynamical game or control system~\cite{mitchell2005reachable}. FAC makes a more limited statement. It summarizes retained authority under the represented body mechanisms, without solving a reachability problem or certifying that any task state remains attainable.

The scalar has a diagnostic role. Prediction and control retain the full body vector $b_t$, while FAC makes capacity trajectories comparable across policies and body mechanisms. A different platform can change the projection without changing the state-space formulation. We therefore evaluate both its ordering against delivered authority and the policy ordering under alternative weights and temperature calibrations.

\subsection{Interoceptive World Model}

Let $o_t$ denote the task and exteroceptive observation and $\tilde b_t$ the noisy interoceptive measurement. Both compared policies receive the same full observation $\bar o_t=[o_t,\tilde b_t]$. IWM asks a narrower question than a task-space world model. Given the present observation, body measurement, and proposed command, it predicts the internal state that command will leave behind. IWM conditions on $(\bar o_t,\tilde b'_t,a_t)$, where $\tilde b'_t$ is a second, independently noisy measurement of $b_t$. It encodes $\bar o_t$ with a multilayer perceptron (MLP) and the token $[\bar o_t,a_t,\tilde b'_t]$ with one gated recurrent unit (GRU) step from a zero state. The concatenated latents and action feed separate prediction heads. The MLP has two 1,024-unit hidden layers. Its latent and the GRU state are each 512-dimensional. For body and FAC head outputs $(h_t^b,h_t^F)=f_\theta(\bar o_t,a_t,\tilde b'_t)$, the one-step predictions are
\begin{align}
\hat b_{t+1}&=\operatorname{clip}(\tilde b'_t+0.1\tanh h_t^b,0,1),\nonumber\\
\hat F_{t+1}&=\operatorname{clip}(F(\hat b_{t+1})+0.05\tanh h_t^F,0,1).
\label{eq:iwm}
\end{align}
The model therefore outputs the next body state and FAC. Auxiliary heads predict FAC, body cost, and body collapse at supervised horizons $\mathcal H=\{1,5,25,100\}$ steps. The loss is
\begin{equation}
\begin{aligned}
\mathcal L={}&\ell_b+\ell_F+1.5\ell_E \\
&+\sum_{h\in\mathcal H}\left(
\ell_{F,h}+0.5\ell_{c,h}+0.25\ell_{\mathrm{col},h}
\right).
\end{aligned}
\label{eq:iwmloss}
\end{equation}
Here $\ell_b$, $\ell_F$, and $\ell_E$ are mean-square errors for next body state, next FAC, and the energy channel. At horizon $h$, $\ell_{F,h}$ and $\ell_{c,h}$ are masked mean-square errors for FAC and body cost, while $\ell_{\mathrm{col},h}$ is class-balanced focal binary cross entropy for body collapse. Targets that cross an episode boundary are masked.

We collect 200,000 transitions from 50 FeverAnt trajectories. The collector mixes stochastic policy behavior with high-action stress, stress-recovery, passive-recovery, and near-collapse segments so that degraded states are represented. The stored data span FAC down to 0.125, and 60.7\% of transitions have FAC below 0.5. A seeded random permutation reserves 10\% of transitions for model selection. Transitions from every collected trajectory also appear in the training set. We upweight degraded samples and fit a three-member bootstrap ensemble for 80 epochs using AdamW with learning rate $3\times10^{-4}$ and minibatches of 65,536 transitions. On this \IWMValidationN-transition holdout, ensemble one-step FAC prediction has RMSE \IWMOneStepRMSE{} and Pearson $r=\IWMOneStepCorrelation$. At the 25-step supervised horizon, IWM has RMSE \IWMHorizonTwentyFiveRMSE{} over \IWMHorizonTwentyFiveN{} valid targets, compared with \PersistenceHorizonTwentyFiveRMSE{} for persistence. These values measure interpolation within collected trajectories, not generalization to unseen trajectories. We then freeze IWM and train PPO from scratch. PPO gradients never update the predictor. After training, the policy is frozen and evaluated without the IWM. This sequence separates body-model fitting, policy optimization, and final measurement.

\subsection{Predictive preservation objective}

The auxiliary horizons in~\eqref{eq:iwmloss} supervise direct prediction heads. Policy shaping uses a separate mechanism. Each ensemble member recursively applies~\eqref{eq:iwm} for $H=5$ steps, holding $\bar o_t$ and the proposed action fixed and replacing $\tilde b'_t$ by the previous prediction $\hat b_{t+h-1}$, again from a zero GRU state. Step $h$ yields $\hat F_{t+h}$. The predicted mean discounted cost and its bounded training value are
\begin{equation}
\hat C_t^H=\frac{1}{H}\sum_{h=1}^{H}\gamma_b^{h-1}(1-\hat F_{t+h}),\quad
\tilde C_t^H=\operatorname{clip}(\hat C_t^H,0,3),
\label{eq:futurecost}
\end{equation}
where $\gamma_b=0.99$ is the body-cost discount and the ensemble mean is taken before clipping. The PPO reward is
\begin{equation}
r_t^{\mathrm{pres}}=r_t^{\mathrm{task}}-0.5v(b_{t+1})-\lambda_f(t)\tilde C_t^H-2(1-E_{t+1})^2,
\label{eq:reward}
\end{equation}
where $v(b)=\tfrac18\sum_j[T_j-0.7]_+^2+\bar D+(1-E)$ is current-body cost. Its coefficient is 0.5, the energy-loss coefficient is 2, and the future-cost coefficient $\lambda_f(t)$ rises linearly from zero to 3 over the first three million training transitions. The forecast is refreshed every eight vector-environment steps; the seven intervening rewards reuse the cached $\tilde C^H$ from the latest refresh, computed for an earlier observation and action. IWM is used only to construct training rewards. The final policy does not query it during evaluation. The primary comparison evaluates this complete objective. It does not attribute every outcome to the forecast term alone.

The terms expose three time scales. The task reward scores the external transition. The current-body term prices heat, damage, and energy already present after that transition. At each refresh, the forecast term assigns the proposed command an estimated five-step capacity consequence, and the separate quadratic energy term increases pressure as reserve falls. The three-member ensemble is averaged in the selected configuration. No uncertainty or collapse-risk bonus is added to~\eqref{eq:futurecost}. The coefficients are fixed during training except for the stated future-cost warmup.

The current-body term reacts to the state reached after an executed action. When refreshed, the forecast term is computed from the preceding observation and proposed action, and assigns a cost to its predicted multi-step consequence. Holding the action fixed does not plan the external task trajectory. It isolates how sustained use of that command changes the body over a short horizon.

\begin{figure*}[t]
  \centering
  \includegraphics[width=\textwidth]{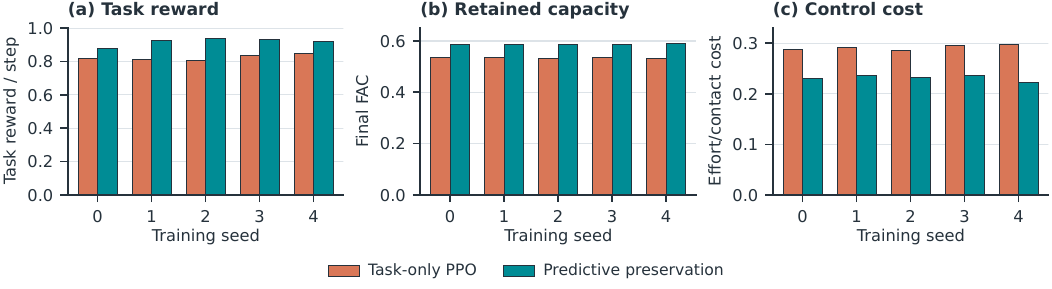}
  \caption{Seed-wise standardized FeverAnt comparison. Each bar is one trained policy averaged over 50 deterministic evaluation episodes. Paired bars share the same training seed ($n=5$ per method). The predictive-preservation configuration is higher on task reward and FAC and lower on effort/contact cost for every seed.}
  \label{fig:policy-results}
\vspace{-0.35cm}
\end{figure*}

\section{BodyFutures-Bench}

BodyFutures-Bench augments MuJoCo control environments~\cite{todorov2012mujoco} with usage-dependent body state. Each task can expose full, noisy, compact latent, or absent interoception. Internal variables evolve from commanded effort, joint velocity, and task-specific loads. They then reduce actuation, corrupt sensing, or alter balance. Table~\ref{tab:bench} summarizes the suite and each task's role in this paper.

\begin{table}[t]
\caption{BodyFutures-Bench mechanisms and evidence roles.}
\label{tab:bench}
\centering
\scriptsize
\setlength{\tabcolsep}{1.7pt}
\begin{tabular}{@{}llll@{}}
\toprule
Task & Internal body state & Capability effect & Evidence role \\
\midrule
FeverAnt & heat, wear, energy & delivered torque & 5 seeds/method \\
ThermalHopper & heat, impact, energy & delivered torque & mechanism \\
WoundWalker & wear, impact, balance & torque/control noise & mechanism \\
NumbArm & numbness, wear, energy & torque/proprioception & mechanism \\
\bottomrule
\end{tabular}
\vspace{-0.55cm}
\end{table}

Across tasks, action changes body state, which then reduces future actuation or sensing. FeverAnt couples temperature and wear to eight actuator-strength multipliers. ThermalHopper adds impact load to three thermal actuators. WoundWalker turns joint damage into weaker, noisier control and a reduced balance reserve. NumbArm couples manipulation load to actuator wear and proprioceptive corruption. FAC summarizes the capability represented by each morphology. Its weights are explicit benchmark definitions that require calibration to platform operating limits.

Every environment uses the same diagnostic interface. A step returns task reward, current body cost, FAC, energy, body stress and damage summaries, collapse status, and both true and noisy body state. Observation modes expose the full body vector, its noisy measurement, a compact latent signal, or no interoceptive channel. Reward modes separate task-only control from energy, current-body, and predictive-preservation objectives. This separation allows task performance and retained capability to be evaluated without reading the shaped training return as the task metric.

\section{Experiments}

Experiments test four questions. Does predictive preservation retain capacity while maintaining task competence? What control behavior changes? Does FAC order states by delivered authority? Do the assumed body dynamics and forecasting task appear in measured actuator trajectories?

\input{obtained/main_results}

\subsection{Protocol and statistics}

The learned-policy comparison uses FeverAnt with noisy interoception. Independent Gaussian noise with standard deviation 0.03 is added to each normalized body channel and clipped to $[0,1]$. Both policies receive the same noisy task and body observation $\bar o_t$, so task-only PPO is body-state-aware but has no body-preservation term. PPO~\cite{schulman2017ppo} is implemented in Stable-Baselines3~\cite{raffin2021stable}. Both conditions use the same $512$-$512$-$256$ actor and critic, eight parallel environments, and a nominal budget of ten million transitions. Full rollouts produce 10,027,008 transitions through 153 rollout iterations and 1,530 PPO optimization epochs per checkpoint. Shared settings are 8,192 rollout steps per environment, minibatch size 256, 10 epochs, $\gamma_{\mathrm{RL}}=0.99$, generalized advantage estimation (GAE) $\lambda=0.95$, clip range 0.2, entropy coefficient 0.01, value coefficient 0.5, and maximum gradient norm 0.5. The fixed learning rates are $10^{-4}$ for predictive-preservation PPO and $3\times10^{-4}$ for task-only PPO. Training and evaluation terminate only on body collapse or time limit, so kinematic termination cannot select the analyzed body trajectories. Training episodes last 3,000 steps. Deterministic evaluation extends to 5,000 steps to test whether retained capacity remains usable beyond training, using the same reset IDs 0 through 49 for each policy pair.

The task metric is the unshaped Ant reward, separate from~\eqref{eq:reward}. For an episode of length $L$, final FAC, integrated FAC, effort-plus-contact cost, and nominal-command magnitude are
\begin{align}
F_{\mathrm{final}}&=F(b_L), & F_{\mathrm{int}}&=\frac{1}{L}\sum_{t=1}^{L}F(b_t),\nonumber\\
C_{\mathrm{ctrl}}&=\frac{1}{L}\sum_{t=1}^{L}(1+r_t^{\mathrm{fwd}}-r_t^{\mathrm{task}}), &
A_{\mathrm{nom}}&=\frac{1}{L}\sum_{t=1}^{L}\frac{\|a_t\|_1}{8},
\label{eq:metrics}
\end{align}
where $r_t^{\mathrm{fwd}}$ is forward reward. The first quantity measures the terminal body state. The second measures retained capacity throughout the trajectory. The third follows the exact MuJoCo reward decomposition, and the fourth is the mean absolute nominal command.

The evidence families use their natural independent units. IWM fitting uses 50 trajectories and a 90/10 random split of 200,000 transitions. Policy evaluation uses five training seeds per method and 50 episodes per seed. Thermal identification fits 61 motor sessions and holds out eight, while PMSM forecasting uses four outer folds split by whole session.

The training seed is the independent unit. It initializes one policy optimization run and its environment streams. An evaluation episode is a reset trajectory of a frozen trained policy. Episodes measure within-policy variation but are not treated as independent trained controllers. We report mean and sample standard deviation across seeds after first averaging 50 episodes within each seed. Paired hierarchical 95\% intervals resample the \NumPolicySeeds{} shared training seeds, then shared episode IDs within each resampled seed, for 20,000 replicates. All per-episode records are retained.

\subsection{Does predictive preservation retain capacity?}

Across \NumPolicySeeds{} paired training seeds, predictive-preservation PPO improves task reward by \TaskGainPct\% and final FAC by \FACGainPct\% (Table~\ref{tab:main-results}). Integrated FAC rises by \IFACGainPct\%, so the separation is not confined to the final state. Every one of the \TotalEvalEpisodes{} episodes per method reaches the 5,000-step time limit without body collapse. The FAC comparison therefore does not condition on survival. Figure~\ref{fig:policy-results} shows that all five paired changes favor the predictive-preservation configuration on each displayed metric.

These results show a joint improvement for this configuration and morphology. The comparison evaluates two complete, fixed configurations, including their disclosed learning rates. It does not establish that the forecast term alone, rather than the current-body or energy terms, causes the gains. It also does not establish the same tradeoff on every benchmark task.

\subsection{What behavior changes?}

Predictive-preservation PPO reduces the mean absolute nominal command by \ActionReductionPct\% and the MuJoCo effort-plus-contact cost by \ControlReductionPct\%. The latter accounts for \RewardCostFraction\% of the observed mean task-reward difference because the task metric already subtracts these costs. Mean forward reward rises from \TaskOnlyForward{} to \IWMForward{}, although its paired interval includes zero. The result therefore reflects primarily more economical control, with no separate evidence for higher locomotion speed. Predictive body costs add a longer consequence to the common task objective. Sustained commands heat the actuators, consume energy, accumulate damage, and reduce later delivered torque. The learned policy uses the body less aggressively while maintaining task performance.

\begin{figure*}[t]
  \centering
  \includegraphics[width=\textwidth]{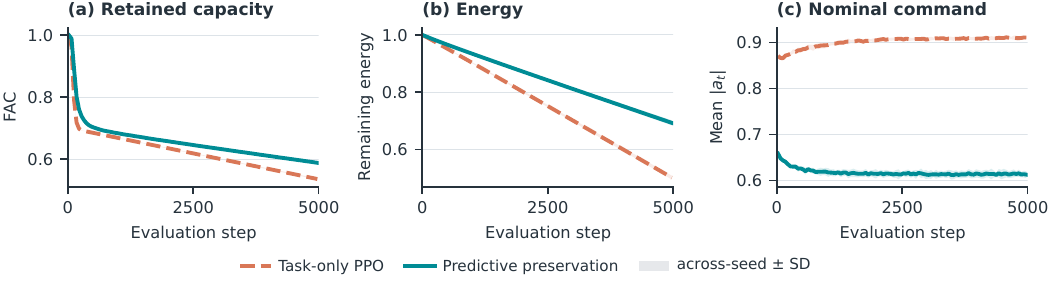}
  \caption{Five-seed temporal profiles over 5,000-step evaluations. Lines average 50 episodes within each policy and then five policies; shading is sample standard deviation across training seeds. Every trajectory reaches the time limit.}
  \label{fig:temporal}
\vspace{-0.2cm}
\end{figure*}

The time profiles in Fig.~\ref{fig:temporal} show how this difference develops. The command-magnitude gap appears early and persists. Remaining energy then separates throughout the rollout, while the FAC gap widens after the common initial transient. All trajectories have equal length, so these profiles are not distorted by one method losing difficult episodes earlier. They describe a policy that conserves the body continuously rather than a terminal-score artifact.

\begin{figure*}[t]
  \centering
  \includegraphics[width=\textwidth]{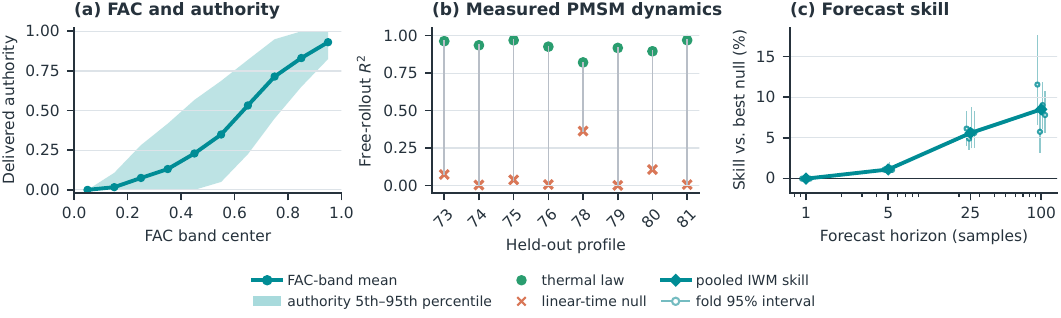}
  \caption{FAC validation against delivered authority and measured-actuator grounding. (a) FAC-bin mean and 5th--95th percentiles of delivered authority over \AuthorityN{} simulator states ($\rho=\AuthorityRho$). (b) Free-rollout $R^2$ for eight held-out motor sessions and an in-session linear-time null; horizontal marks are medians. (c) Pooled IWM skill over the stronger temporal null; thin marks are \MotorBootstrap-resample whole-session 95\% intervals for four folds.}
  \label{fig:physical}
\end{figure*}

\subsection{Does FAC correspond to action authority?}
\label{sec:authority-result}

FAC contains terms that do not appear in the delivered-torque map, including energy, and its temperature normalization differs from~\eqref{eq:authority}. We sweep a $41^3$ grid over homogeneous damage, temperature, and energy states and separately compute mean actuator strength. Within the simulator, FAC has tie-corrected Spearman association $\rho=\AuthorityRho$ across \AuthorityN{} states (Fig.~\ref{fig:physical}a). A live environment probe at 11 levels along each degradation pathway, \AuthorityProbeN{} settings in total, confirms that the command path applies the corresponding strength to delivered torque. FAC is therefore informative about action authority, although its spread within a FAC band shows that it is not an exact substitute for the full body state.

We also rescore the stored canonical trajectories with six FAC weight sets and two temperature calibrations, yielding 12 definitions. Predictive-preservation PPO retains higher final FAC in all 12, with a smallest mean paired margin of 0.0041. This fixed-policy analysis tests evaluation sensitivity, not invariance to retraining under a different objective.

\subsection{Grounding in measured actuator dynamics}
\label{sec:physical}

We use a public Paderborn permanent-magnet synchronous motor (PMSM) dataset~\cite{kirchgaessner2021pmsm,kirchgaessner2021dataset}. It contains \MotorSamples{} measurements at 2 Hz across \MotorSessions{} load-profile sessions, totaling \MotorHours{} hours. Current, speed, torque, coolant temperature, and component temperatures are measured on a dynamometer.

We first test the thermal form used by the benchmark. A first-order winding-temperature law
$\dot T=k_I(i_d^2+i_q^2)-k_TT+k_CT_{\mathrm{cool}}+k_0$ is identified by pooled least squares on \MotorTrain{} complete sessions, where $i_d$ and $i_q$ are direct- and quadrature-axis currents and $T_{\mathrm{cool}}$ is coolant temperature. The deterministic split sorts sessions by profile ID and reserves the \MotorHeldout{} highest-ID sessions before fitting. Parameters are then fixed. Free rollouts begin at each held-out session's measured initial temperature and use only its measured current and coolant inputs. The median held-out $R^2$ is \MotorRtwo{}, compared with \MotorNullRtwo{} for an in-session best linear time trend. All \MotorHeldout{}/\MotorHeldout{} sessions improve the null by more than 0.1 (Fig.~\ref{fig:physical}b). The fitted thermal time constant is \MotorTau{} s, about \MotorAcceleration{} times the FeverAnt time constant at its 20 Hz control rate. The benchmark preserves a supported heating-and-cooling form while accelerating its time scale.

The benchmark accelerates degradation to expose body-management effects within tractable control horizons. The motor study evaluates the supported mechanism form rather than claiming a quantitatively matched digital twin.

We next test the prediction task. The IWM architecture is fitted to PMSM transitions using four outer folds split by whole session. Its operating-input vector is $[i_d,i_q,\text{speed}]$. The three body targets are normalized winding temperature, a causal remaining-throughput budget from measured electrical power, and cumulative over-temperature exposure. Every scaling constant is fitted on training sessions only. Body-state root-mean-square error (RMSE) is compared with the stronger of persistence and linear extrapolation at each horizon. Relative skill is $\MotorSkillOne\%$, $\MotorSkillFive\%$, $\MotorSkillTwentyFive\%$, and $\MotorSkillOneHundred\%$ at 1, 5, 25, and 100 samples. At 2 Hz, the last two horizons correspond to 12.5 and 50 s. A \MotorBootstrap-resample bootstrap over whole sessions gives intervals above zero in all four folds at both longer horizons. These results ground internal-state forecasting on a measured actuator, without implying closed-loop robot deployment.

\section{Discussion and Limitations}

The evidence supports a focused claim. On FeverAnt, the complete predictive-preservation training configuration yields higher task reward and retained capacity than task-only PPO. FAC tracks delivered authority, and measured motor trajectories support the thermal and forecasting forms. The method should be understood as a complete predictive-preservation training system rather than a claim that one architectural component is uniquely responsible.

The three evidence levels answer different questions. Policy evaluation measures whether the complete training system changes long-horizon control. The authority sweep asks whether FAC orders the capability that the simulator actually delivers, independently of learned returns. The motor study asks whether the thermal law and forecasting problem remain meaningful on measured actuator trajectories. Agreement across these levels supports the interpretation of FAC as a control-relevant proxy, but it does not turn the actuator data into a robot-level policy evaluation.

IWM changes training rather than deployment. Once PPO is complete, the frozen policy maps the same noisy task and body observation used by the task-only baseline directly to action. Recursive model calls and ensemble evaluation are absent at execution time. This design avoids predictor latency during control, but it also means that adaptation to body processes outside the training distribution must already be encoded in the policy observation-response map.

FAC and IWM serve different roles. The body vector preserves mechanism-specific information for prediction and policy input. FAC compresses that vector for evaluation and for a common preservation signal. Keeping both prevents a low-dimensional score from becoming the model state. It also exposes where calibration enters the system: the body transition specifies how use changes the platform, while the FAC projection specifies how those changes are valued as retained capability. The authority experiment evaluates the second choice against the simulator's delivered-action map.

A physical deployment would require the same separation. Body channels should correspond to measurable or inferable processes that alter actuation or sensing. Their transition model should be fitted with complete operating trajectories that include both loading and recovery. FAC scaling should follow actuator limits, energy reserve, and mission requirements, then be checked against measured command delivery. The present motor study addresses the transition-model step for temperature. It does not calibrate all FeverAnt channels or determine mission-specific FAC weights. Those tasks remain platform-dependent.

Prediction coverage is another design constraint. The FeverAnt predictor dataset deliberately contains stress, recovery, passive-recovery, and near-collapse segments. 60.7\% of its transitions lie below FAC 0.5. The collection was designed to cover degraded body states likely to be queried during training, but it is not a guarantee under a new morphology or unmodeled fault. An unseen degradation pathway cannot be regulated merely by assigning it a cost after the fact. It must affect a sensed or inferred body variable and appear in the data used to identify its dynamics.

Five boundaries matter. First, the standardized policy claim is limited to one simulated morphology. The remaining benchmark tasks expose different degradation mechanisms but do not serve as transfer evidence here. Second, the learned-policy experiment compares complete configurations with disclosed learning rates and does not isolate the forecast contribution. Third, predictive interoception requires the relevant degradation pathway to be observable or inferable from the supplied body signals. Fourth, FAC is a designed scalar projection. Its weights require platform calibration, and the authority association does not make FAC sufficient for control. The sensitivity study rescored fixed policies and does not establish invariance to retraining. Fifth, the PMSM study supports actuator-level dynamics and forecasts, not an embodied robot controller. The benchmark runs degradation about \MotorAcceleration{} times faster than the measured thermal process.

\section{Conclusion}

Self-induced degradation couples present control to future embodied capability. BodyFutures represents this coupling through body-state dynamics and FAC. IWM supplies predicted body effects to the complete predictive-preservation objective. On FeverAnt, predictive-preservation PPO retains more FAC, incurs less effort-plus-contact cost, and obtains higher task reward. Delivered-torque analysis and measured PMSM trajectories connect the formulation to physical action authority. A robot should model what its actions do to the world and what those actions leave its own body capable of doing next.


\bibliographystyle{IEEEtran}
\bibliography{references}

\end{document}

%% file: obtained/macros.tex
\newcommand{\NumPolicySeeds}{5}

\newcommand{\TotalEvalEpisodes}{250}
\newcommand{\TaskGainPct}{11.5}
\newcommand{\FACGainPct}{9.8}
\newcommand{\IFACGainPct}{5.1}
\newcommand{\ControlReductionPct}{20.5}
\newcommand{\ActionReductionPct}{31.6}
\newcommand{\TaskOnlyForward}{0.116}
\newcommand{\IWMForward}{0.151}
\newcommand{\RewardCostFraction}{63.2}
\newcommand{\IWMValidationN}{20,000}
\newcommand{\IWMOneStepRMSE}{0.0089}
\newcommand{\IWMOneStepCorrelation}{0.999}
\newcommand{\IWMHorizonTwentyFiveN}{19,968}
\newcommand{\IWMHorizonTwentyFiveRMSE}{0.0355}
\newcommand{\PersistenceHorizonTwentyFiveRMSE}{0.0459}
\newcommand{\AuthorityRho}{0.847}
\newcommand{\AuthorityN}{68,921}
\newcommand{\AuthorityProbeN}{33}
\newcommand{\MotorHours}{184.8}
\newcommand{\MotorSessions}{69}
\newcommand{\MotorSamples}{1,330,816}
\newcommand{\MotorTrain}{61}
\newcommand{\MotorHeldout}{8}
\newcommand{\MotorRtwo}{0.931}
\newcommand{\MotorNullRtwo}{0.022}
\newcommand{\MotorTau}{318.2}
\newcommand{\MotorAcceleration}{31.8}
\newcommand{\MotorSkillOne}{-0.03}
\newcommand{\MotorSkillFive}{1.10}
\newcommand{\MotorSkillTwentyFive}{5.59}
\newcommand{\MotorSkillOneHundred}{8.50}
\newcommand{\MotorBootstrap}{2,000}

%% file: obtained/main_results.tex
\begin{table}[t]
\caption{Standardized FeverAnt evaluation. Values are mean $\pm$ SD across five seeds with 50 episodes per seed. $\Delta$ gives paired hierarchical 95\% CIs.}
\label{tab:main-results}
\centering
\scriptsize
\setlength{\tabcolsep}{3.0pt}
\begin{tabular}{@{}lccc@{}}
\toprule
Metric & Task-only & \shortstack{Predictive\\preservation} & $\Delta$ [95\% CI] \\
\midrule
Task reward $\uparrow$ & $0.824 \pm 0.016$ & \textbf{$0.919 \pm 0.025$} & $0.095$ $[0.065,0.124]$ \\
Final FAC $\uparrow$ & $0.535 \pm 0.002$ & \textbf{$0.588 \pm 0.003$} & $0.053$ $[0.050,0.056]$ \\
Integrated FAC $\uparrow$ & $0.625 \pm 0.001$ & \textbf{$0.657 \pm 0.002$} & $0.032$ $[0.030,0.034]$ \\
Effort/contact $\downarrow$ & $0.292 \pm 0.005$ & \textbf{$0.232 \pm 0.006$} & $-0.060$ $[-0.069,-0.053]$ \\
\bottomrule
\end{tabular}
\vspace{-0.55cm}
\end{table}